\documentclass[11pt]{article}

\usepackage[preprint]{acl}
\usepackage{times}
\usepackage{latexsym}
\usepackage[T1]{fontenc}
\usepackage[utf8]{inputenc}
\usepackage{microtype}
\usepackage{inconsolata}
\usepackage{graphicx}
\usepackage{booktabs}
\usepackage{amsmath}
\usepackage{amssymb}

\title{Task Flags or Geometry? Disentangling Input Conditioning, Dimensionality Budgets, and Field Provenance in Text Embeddings}

\author{Mounika Kamsali Veera \\
  Independent Researcher \\
  \texttt{lahari2mounika@gmail.com} \\\And
  Aditya Mulik \\
  Northeastern University \\
  \texttt{aditya.mulik@gmail.com}}

\begin{document}
\maketitle

\begin{abstract}
Text embedding pipelines rarely pass raw input to an encoder; instead, they add API task flags, inline instructions, truncation, and prepended document titles, mixing model quality with wrapper choices. We separate these factors across two Gemini API encoders (Gemini-001 and Gemini-2), two open encoders (BGE-small and E5-small), and TF-IDF on SciFact, STS-B, Banking77, and 20 Newsgroups. Our API probe shows consecutive releases change behavior without warning: Gemini-001 responds to \texttt{taskType} and \texttt{title}, whereas Gemini-2 accepts both parameters while returning unchanged vectors. Conditioning helps only through each model's trained interface, and linear probes absorb global shifts that hurt unsupervised retrieval and clustering by compressing vector geometry and narrowing cosine margins. When aligned cues conflict with inline instructions, the text overrides the flag and lowers SciFact nDCG@10 by \mbox{$3.5$--$9.8$} points on every encoder. Under Matryoshka slicing, $768$-d vectors preserve quality; $128$-d vectors with aligned flags keep coarse tasks near bare $3072$-d levels, yet body-anchored retrieval drops sharply. Prepending titles inline helps claims that share title words but hurts body-anchored claims unless an honored API title field is used.
\end{abstract}

\section{Introduction}

When a retrieval system upgrades from Gemini-001 to Gemini-2, engineers typically keep the surrounding wrapper intact: the same \texttt{taskType} flags, structured \texttt{title} field, $256$-d truncation, and inline prefixes \citep{lee2025gemini,su2023instructor,asai2023tart}. If downstream accuracy shifts after the upgrade, standard evaluations attribute the change to the new weights, even if the newer endpoint no longer honors those API parameters.

Benchmarks such as MTEB \citep{muennighoff2023mteb} combine encoder weights and wrapper choices into a single average score. Prior work shows that minor formatting changes can swing language model outputs \citep{sclar2024quantifying}, and instruction-tuned retrievers remain sensitive to complex directives \citep{weller2025followir}. In automated embedding workflows, \citet{elassadi2026autoembed} similarly find that coding agents raise retrieval and similarity scores largely by conditioning inputs on task names rather than improving model weights. When an endpoint ignores \texttt{taskType}, or when prepended titles benefit only queries with lexical title overlap, aggregate averages credit the wrong part of the pipeline.

We organize our study around four questions and then examine the geometry and retrieval examples behind them:

\noindent\textbf{RQ1.} Do API endpoints consistently honor \texttt{taskType} and \texttt{title}, and when does conditioning help? Gemini-001 responds to both parameters, whereas Gemini-2 returns identical vectors and changes truncated slice norms. Conditioning helps only through each model's trained interface and mainly changes unsupervised tasks rather than linear probes.

\noindent\textbf{RQ2.} What happens when an aligned flag or prefix meets a contradictory instruction? The inline text overrides the flag and lowers SciFact retrieval on every encoder.

\noindent\textbf{RQ3.} How does conditioning interact with Matryoshka truncation? Slicing to $768$-d loses little accuracy; at $128$-d, aligned flags hold up on coarse similarity and clustering, while body-anchored retrieval drops substantially.

\noindent\textbf{RQ4.} How do inline titles, API title fields, and boilerplate metadata affect retrieval with and without title overlap? Inline titles help title-overlapping claims but hurt body-anchored claims; a working API title field avoids that drop.

\section{Related Work}

\begin{table*}[t]
\centering
\footnotesize
\renewcommand{\arraystretch}{0.88}
\setlength{\tabcolsep}{3.0pt}
\begin{tabular}{@{}llrrrrr@{}}
\toprule
\textbf{Model} & \textbf{Conditioning Mode} & \multicolumn{1}{c}{\textbf{SciFact}} & \multicolumn{1}{c}{\textbf{STS-B}} & \multicolumn{1}{c}{\textbf{Banking77}} & \multicolumn{1}{c}{\textbf{20NG}} & \multicolumn{1}{c@{}}{\textbf{Macro}} \\
 & & \multicolumn{1}{c}{(nDCG@10)} & \multicolumn{1}{c}{(Spearman $\rho$)} & \multicolumn{1}{c}{(Macro-F1)} & \multicolumn{1}{c}{(V-meas.)} & \multicolumn{1}{c@{}}{\textbf{Avg.}} \\
\midrule
Gemini-001 (v1) & Bare (no flag, no prefix) & \textbf{96.04} & 85.33 & 97.00 & 51.89 & 82.56 \\
 & Flag-Aligned & 95.95 & \textbf{89.01}\rlap{$^{\dagger}$} & \textbf{97.33} & \textbf{54.23} & \textbf{84.13} \\
 & Prefix-Aligned & 93.59\rlap{$^{\dagger}$} & 86.62 & 96.66 & 50.55 & 81.85 \\
 & Flag-Mismatched & 90.12\rlap{$^{\dagger}$} & 78.12\rlap{$^{\dagger}$} & 96.68 & 31.43\rlap{$^{\dagger}$} & 74.09 \\
 & Conflict & 90.30\rlap{$^{\dagger}$} & 87.80 & 96.68 & 40.22\rlap{$^{\dagger}$} & 78.75 \\
\midrule
Gemini-2 (v2) & Bare (no flag, no prefix) & \textbf{96.04} & 77.92 & \textbf{96.35} & \textbf{52.98} & \textbf{80.82} \\
 & Prefix-Aligned & 94.13\rlap{$^{\dagger}$} & \textbf{86.75}\rlap{$^{\dagger}$} & 94.65 & 45.21\rlap{$^{\dagger}$} & 80.18 \\
 & Prefix-Mismatched & 89.97\rlap{$^{\dagger}$} & 83.03\rlap{$^{\dagger}$} & 94.98 & 44.93\rlap{$^{\dagger}$} & 78.23 \\
 & Conflict & 90.62\rlap{$^{\dagger}$} & 83.37\rlap{$^{\dagger}$} & 95.33 & 51.40 & 80.18 \\
\midrule
BGE-small & Bare & \textbf{84.11} & \textbf{85.81} & 92.26 & \textbf{42.15} & \textbf{76.08} \\
 & Prefix-Aligned & 83.42 & 84.08\rlap{$^{\ast}$} & 90.83 & 31.95\rlap{$^{\dagger}$} & 72.57 \\
 & Prefix-Mismatched & 77.33\rlap{$^{\dagger}$} & 83.84\rlap{$^{\ast}$} & \textbf{92.92} & 35.13\rlap{$^{\dagger}$} & 72.31 \\
 & Conflict & 75.35\rlap{$^{\dagger}$} & 81.67\rlap{$^{\dagger}$} & 89.24\rlap{$^{\dagger}$} & 32.76\rlap{$^{\dagger}$} & 69.76 \\
\midrule
E5-small & Bare & 81.69 & 84.97 & 84.46 & 28.36 & 69.87 \\
 & Prefix-Aligned (\texttt{query:}/\texttt{passage:}) & \textbf{82.37} & \textbf{86.66}\rlap{$^{\ast}$} & \textbf{85.45} & \textbf{30.28} & \textbf{71.19} \\
 & Prefix-Mismatched & 78.76\rlap{$^{\dagger}$} & 83.60 & 84.08 & 21.64\rlap{$^{\dagger}$} & 67.02 \\
 & Conflict & 72.56\rlap{$^{\dagger}$} & 86.29 & 85.17 & 30.04 & 68.51 \\
\midrule
TF-IDF & Bare & 76.75 & 67.78 & 76.33 & 11.78 & 58.16 \\
\bottomrule
\end{tabular}
\caption{Full-dimension conditioning results across four tasks ($\times 100$). Best score per model in each column is \textbf{bold}. Paired bootstrap significance vs.\ each model's Bare baseline: $^{\ast}p < 0.05$, $^{\dagger}p < 0.005$.}
\label{tab:conditioning}
\end{table*}

\paragraph{Conditioned and Matryoshka Embeddings.} Early contrastive encoders learned a single task-agnostic representation space \citep{reimers2019sentence,karpukhin2020dpr,gao2021simcse,izacard2022contriever,ni2022gtr}. Because retrieval, semantic similarity, and clustering value different notions of closeness, later models introduced explicit conditioning through natural-language instructions \citep{su2023instructor,asai2023tart}, asymmetric \texttt{query:}/\texttt{passage:} tags \citep{wang2022e5}, selective query prompts \citep{xiao2024bge}, or LLM-scale instruction tuning \citep{wang2024e5mistral,muennighoff2025gritlm,lee2025nvembed}. Yet even instruction-trained retrievers struggle with complex directives and superficial prompt formatting \citep{weller2025followir,weller2025promptriever,sclar2024quantifying}. Separately, Matryoshka Representation Learning trains nested embedding prefixes so practitioners can truncate vectors to smaller dimensions without retraining \citep{kusupati2022matryoshka}. \citet{lee2025gemini} pair structured \texttt{taskType} API flags with Matryoshka dimensions in Gemini Embedding, without testing whether API contracts remain consistent across model releases or under conflicting inline cues.

\paragraph{Benchmarks, Geometry, and Field Provenance.} Multi-task suites such as BEIR \citep{thakur2021beir}, MTEB \citep{muennighoff2023mteb}, and MMTEB \citep{enevoldsen2025mmteb} standardized embedding evaluation across retrieval, similarity, classification, and clustering, though aggregate scores rarely separate representation geometry from input formatting or metadata choices. In video retrieval, MVEB shows that adding an audio stream helps only when dataset labels relied on audio and hurts performance otherwise \citep{elassadi2026mveb}; our document-title split tests an analogous effect for text. Classic multi-field retrieval avoids title dilution by weighting titles separately from body text \citep{robertson2004bm25f}. Meanwhile, representation studies document narrow, cone-like anisotropy in pretrained models \citep{ethayarajh2019contextual} and note that supervised linear probes can absorb shifts that still degrade unsupervised similarity \citep{hewitt2019designing}. Here, we test API contracts, cue conflicts, truncation budgets, and field provenance side by side across the same four tasks.

\section{Experimental Setup}

\paragraph{Tasks and Metrics.} We evaluate four English tasks ($0$--$100$ scale, seed $42$) plus their unweighted macro-average: (1) SciFact \citep{wadden2020scifact} via BEIR \citep{thakur2021beir}, $300$ claims over $1{,}000$ abstracts ($283$ gold, $717$ distractors), using nDCG@10 \citep{jarvelin2002cumulated} and Recall@10; (2) STS-B \citep{cer2017stsb}, $400$ MTEB pairs \citep{muennighoff2023mteb}, using Spearman's $\rho$; (3) Banking77 \citep{casanueva2020banking77}, $20$ classes ($15$/$15$ train/test), using Macro-F1 of a logistic-regression probe ($C=1.0$); and (4) 20 Newsgroups \citep{lang1995newsweeder,muennighoff2023mteb}, $8$ topics ($50$ texts each), clustered via $k$-means ($k=8$, $20$ restarts) and scored by V-measure \citep{rosenberg2007vmeasure}.

\begin{figure*}[t]
  \centering
  \includegraphics[width=\textwidth]{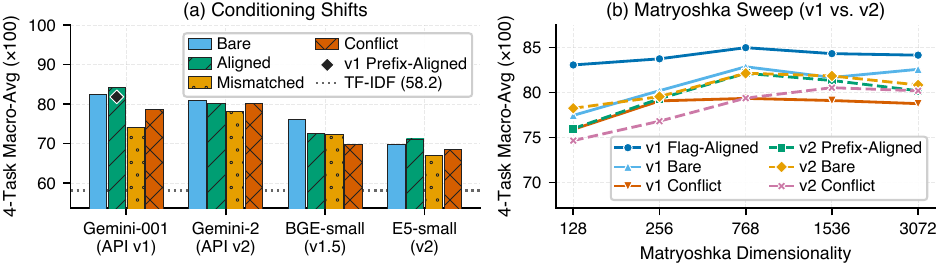}
  \caption{(a) Full-dimension macro-average per encoder; dotted line: TF-IDF ($58.16$). ``Aligned'' is Flag-Aligned on v1 and Prefix-Aligned elsewhere. (b) Matryoshka sweep ($L_2$-normalized); v2 Prefix-Aligned and Conflict coincide at $3072$-d.}
  \label{fig:fig1}
\end{figure*}

\paragraph{Models and API Contract Probe.} We test two $3072$-d API encoders: Gemini-001 (v1, \texttt{gemini-embedding-001}) \citep{lee2025gemini} and Gemini-2 (v2, \texttt{gemini-embedding-2}). We also test two $384$-d open encoders, BGE-small (BGE, \texttt{BAAI/\allowbreak bge-small-en-v1.5}) \citep{xiao2024bge} and E5-small (E5, \texttt{intfloat/\allowbreak e5-small-v2}) \citep{wang2022e5}, along with TF-IDF ($50$-d TruncatedSVD for 20NG). We probe both Gemini endpoints on $50$ SciFact abstracts with six \texttt{taskType} flags (Table~\ref{tab:audit}), \texttt{title} under \texttt{RETRIEVAL\_DOCUMENT}, and \texttt{outputDimensionality=256}, comparing each probe to a full-dimension call without a flag or title.

\paragraph{Conditioning and Matryoshka Sweep.} We compare five modes: Bare (raw text); Flag-Aligned (matched \texttt{taskType}, v1 only); Prefix-Aligned (matched inline prefix, e.g., \textit{``Represent this sentence for semantic similarity:''} or \textit{``Represent this document for topic clustering:''}; ``Aligned'' in Figure~\ref{fig:fig1}(a)); Flag-/Prefix-Mismatched (cues swapped across tasks, e.g., \texttt{CLASSIFICATION} on SciFact); and Conflict (an aligned cue plus a contradictory instruction, e.g., \texttt{CLUSTERING} with \textit{``Score sentence paraphrase similarity:''}, or \texttt{RETRIEVAL\_QUERY} with \textit{``Classify customer banking intent:''}). Table~\ref{tab:conditioning} omits v2 flag rows as no-ops. BGE uses its official SciFact query cue and our prefixes elsewhere; E5 uses \texttt{query:}/\texttt{passage:}. For Gemini, we truncate to $d \in \{128, 256, 768, 1536, 3072\}$ and $L_2$-normalize.

\begin{table}[b]
\centering
\footnotesize
\renewcommand{\arraystretch}{0.88}
\setlength{\tabcolsep}{2.2pt}
\begin{tabular}{@{}lcccc@{}}
\toprule
\textbf{API Parameter} & \multicolumn{2}{c}{Gemini-001} & \multicolumn{2}{c@{}}{Gemini-2} \\
\cmidrule(lr){2-3} \cmidrule(l){4-5}
(vs.\ unflagged / full) & $\overline{\cos}$ & $\max|\Delta|$ & $\overline{\cos}$ & $\max|\Delta|$ \\
\midrule
\texttt{RETRIEVAL\_QUERY} & 0.9999 & 0.0017 & 1.0000 & 0.0 \\
\texttt{RETRIEVAL\_DOC} & 0.9144 & 0.1191 & 1.0000 & 0.0 \\
\texttt{SEMANTIC\_SIM} & 0.8482 & 0.0838 & 1.0000 & 0.0 \\
\texttt{CLASSIFICATION} & 0.8920 & 0.0758 & 1.0000 & 0.0 \\
\texttt{CLUSTERING} & 0.8926 & 0.0642 & 1.0000 & 0.0 \\
\texttt{FACT\_VERIF} & 0.9752 & 0.0252 & 1.0000 & 0.0 \\
\midrule
\texttt{title} (vs.\ \texttt{RET\_DOC}) & 0.9925 & 0.0375 & 1.0000 & 0.0 \\
\texttt{dim=256} $\|\cdot\|_2$ & \multicolumn{2}{c}{$0.383 \pm 0.009$} & \multicolumn{2}{c@{}}{$1.000 \pm 0.000$} \\
\bottomrule
\end{tabular}
\caption{50-text API audit ($\overline{\cos}$: mean cosine; $\max|\Delta|$: max coord.\ diff.); v2 ignores flags and \texttt{title}.}
\label{tab:audit}
\end{table}

\paragraph{Field Provenance, Geometry, and Inference.} A SciFact claim is Title-anchored ($n=222$) if it shares a non-stopword token with a gold title, and Body-anchored ($n=78$) otherwise. We compare Body-only, Title-only, Title+Body (``\textit{title. body}''), API Title, and +Metadata (prefixed with \textit{``Document Type: Biomedical Research Abstract | Source: PubMed | ''}). We also measure two $L_2$-normalized geometry diagnostics: corpus anisotropy (mean off-diagonal pairwise cosine among documents) and SciFact retrieval margin (top gold minus top non-gold distractor cosine). Significance marks and $95\%$ CIs in Tables~\ref{tab:conditioning}--\ref{tab:provenance} use $1{,}000$-resample two-sided paired bootstraps \citep{bergkirkpatrick2012empirical}.

\section{Results and Analysis}

\subsection{RQ1: API Contract Audit and Conditioning}

Table~\ref{tab:audit} shows that consecutive Gemini releases changed API behavior without raising errors. On v1, \texttt{taskType} and \texttt{title} shift embeddings (mean cosine drops as low as $0.85$) and a $256$-d call returns norm $0.38$; on v2, both parameters are exact no-ops and $256$-d outputs arrive unit-normalized. Pipelines assuming conditioning fail quietly across upgrades; as \citet{shah2026auditing} show for agent harnesses, deterministic boundary checks catch failures standard logs miss.

\begin{table*}[t]
\centering
\footnotesize
\renewcommand{\arraystretch}{0.88}
\setlength{\tabcolsep}{4.5pt}
\begin{tabular}{@{}ll r@{\hspace{5.5pt}}l r@{\hspace{5.5pt}}l@{}}
\toprule
\textbf{Model} & \textbf{Contrast} & \multicolumn{2}{c}{\textbf{Title-anchored ($n=222$)}} & \multicolumn{2}{c@{}}{\textbf{Body-anchored ($n=78$)}} \\
\midrule
Gemini-001 (v1) & Title+Body $-$ Body-only & $+0.11$ & {\scriptsize $[-0.17,+0.50]$} & $\mathbf{-0.76}$\rlap{$^{\ast}$} & {\scriptsize $[-1.43,-0.17]$} \\
 & API Title $-$ Title+Body & $+0.05$ & {\scriptsize $[-0.02,+0.18]$} & $\mathbf{+0.93}$\rlap{$^{\dagger}$} & {\scriptsize $[+0.26,+1.69]$} \\
 & Title-only $-$ Body-only & $\mathbf{-3.04}$\rlap{$^{\dagger}$} & {\scriptsize $[-4.73,-1.40]$} & $\mathbf{-10.73}$\rlap{$^{\dagger}$} & {\scriptsize $[-16.23,-5.76]$} \\
\midrule
Gemini-2 (v2) & Title+Body $-$ Body-only & $+0.40$ & {\scriptsize $[-0.39,+1.07]$} & $-0.26$ & {\scriptsize $[-1.76,+1.16]$} \\
 & API Title $-$ Title+Body & $-0.40$ & {\scriptsize $[-1.07,+0.39]$} & $+0.26$ & {\scriptsize $[-1.16,+1.76]$} \\
\midrule
BGE-small & Title+Body $-$ Body-only & $+0.95$ & {\scriptsize $[-0.02,+2.02]$} & $-0.90$ & {\scriptsize $[-4.33,+2.37]$} \\
E5-small & Title+Body $-$ Body-only & $\mathbf{+3.03}$\rlap{$^{\dagger}$} & {\scriptsize $[+0.85,+5.04]$} & $+0.95$ & {\scriptsize $[-3.86,+5.82]$} \\
TF-IDF & Title+Body $-$ Body-only & $\mathbf{+2.21}$\rlap{$^{\ast}$} & {\scriptsize $[+0.51,+4.21]$} & $\mathbf{-2.86}$\rlap{$^{\dagger}$} & {\scriptsize $[-4.85,-1.16]$} \\
\bottomrule
\end{tabular}
\caption{SciFact provenance $\Delta$nDCG@10 ($\times 100$, $95\%$ CI). Significant differences ($p < 0.05$) are \textbf{bold}; $^{\ast}p<0.05$, $^{\dagger}p<0.005$. On v2, API Title equals Body-only ($\cos=1.0$).}
\label{tab:provenance}
\end{table*}

\begin{figure*}[t]
  \centering
  \includegraphics[width=\textwidth]{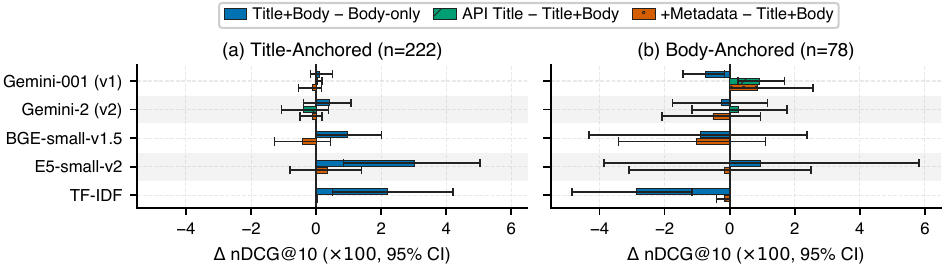}
  \caption{SciFact provenance $\Delta$nDCG@10 ($95\%$ CI; positive values favor the first-named format). Inline titles hurt Body-anchored claims on TF-IDF and v1; v1's API Title field adds $+0.93$ over Title+Body.}
  \label{fig:fig2}
\end{figure*}

Downstream, conditioning helps only through each model's trained interface (Table~\ref{tab:conditioning}, Figure~\ref{fig:fig1}(a)). On v1, native Flag-Aligned gives the best macro-average ($+1.6$ over Bare), Prefix-Aligned falls below Bare, and Flag-Mismatched costs 20NG clustering $20$ points. v2 starts well below v1 on STS-B, and Prefix-Aligned recovers STS-B only by giving up SciFact and 20NG. The two open encoders show the same interface dependence. E5, pretrained with \texttt{query:}/\texttt{passage:} tags, improves on all four tasks. BGE expects prompts only on retrieval queries; it performs best when Bare and drops most on 20NG under prefixes. Banking77 barely moves because a linear probe undoes global shifts, leaving unsupervised retrieval and clustering to absorb the drop.

\subsection{RQ2: Compositional Cue Conflict}

When aligned cues meet contradictory text, the inline instruction takes over, much like compositional failures where individually valid components break once combined \citep{shah2026compositional}. Relative to the aligned condition, Conflict lowers SciFact nDCG@10 by \mbox{$3.5$--$9.8$} points on every encoder (all $p<0.002$) and reduces 20NG V-measure by $14$ points on v1. Because v2 ignores \texttt{taskType}, Conflict behaves there like an ordinary mismatched prefix: SciFact and STS-B drop relative to Prefix-Aligned, while 20NG returns to its Bare level since the aligned prefix had already hurt clustering. Open-model clustering shows no significant change, and Banking77 stays flat on every encoder because the linear probe compensates for the prompt shift.

\subsection{RQ3: Conditioning vs.\ Matryoshka Budgets}

Matryoshka slicing separates moderate from severe compression (Figure~\ref{fig:fig1}(b), Table~\ref{tab:matryoshka}). Cutting Gemini from $3072$-d to $768$-d costs little on retrieval, similarity, or classification; small macro bumps reflect noisy 20NG clustering. At $128$-d ($24\times$ smaller), Flag-Aligned v1 still matches its bare $3072$-d average ($83.0$ vs.\ $82.6$), driven by coarse similarity and clustering; Bare v1 loses about $5$ points, and v2 drops with or without flags. Retrieval is the exception: v1's SciFact score falls to about $90.6$ at $128$-d either way, because ranking gold abstracts among $1{,}000$ candidates needs capacity flags cannot replace.

\subsection{RQ4: Field Provenance on SciFact}

Inline titles help or hurt depending on whether the claim overlaps with the title (Figure~\ref{fig:fig2}, Table~\ref{tab:provenance}). Dropping the body (Title-only) hurts Body-anchored claims on every model. Relative to Body-only, Title+Body improves Title-anchored claims on E5 ($+3.03$) and TF-IDF, but dilutes Body-anchored evidence on TF-IDF and v1. Passing the title through v1's API Title field removes this drop and matches Body-only overall, whereas v2 ignores the field. Constant PubMed boilerplate (+Metadata) leaves nDCG@10 unchanged (all $p \ge 0.20$), since a shared prefix does not skew document ranking the way topic-specific titles do.

\begin{table*}[t]
\centering
\footnotesize
\renewcommand{\arraystretch}{0.88}
\setlength{\tabcolsep}{4.0pt}
\begin{tabular}{@{}llrrrrrrr@{}}
\toprule
\textbf{Model} & \textbf{Mode / Dim} & \textbf{SF-All} & \textbf{SF-Title} & \textbf{SF-Body} & \textbf{STS-B} & \textbf{Banking77} & \textbf{20NG} & \textbf{Macro} \\
\midrule
Gemini-001 (v1) & Bare / $128$ & 90.63 & 94.92 & 78.41 & 83.80 & 95.32 & 40.06 & 77.45 \\
 & Bare / $256$ & 94.68 & 97.58 & 86.45 & 84.83 & 96.00 & 45.23 & 80.19 \\
 & Bare / $768$ & 95.99 & 97.69 & 91.16 & 85.62 & 97.01 & 52.76 & 82.84 \\
 & Bare / $3072$ & 96.04 & \textbf{97.75} & 91.17 & 85.33 & 97.00 & 51.89 & 82.56 \\
\cmidrule(l){2-9}
 & Flag-Aligned / $128$ & 90.61 & 93.88 & 81.29 & 88.04 & 97.00 & 56.54 & 83.04 \\
 & Flag-Aligned / $256$ & 95.15 & 97.12 & 89.55 & 88.75 & 97.33 & 53.67 & 83.73 \\
 & Flag-Aligned / $768$ & \textbf{96.25} & 97.48 & \textbf{92.75} & \textbf{89.15} & \textbf{97.34} & \textbf{57.12} & \textbf{84.96} \\
 & Flag-Aligned / $3072$ & 95.95 & 97.42 & 91.77 & 89.01 & 97.33 & 54.23 & 84.13 \\
\cmidrule(l){2-9}
 & Conflict / $128$ & 82.24 & 88.01 & 65.81 & 86.59 & 95.99 & 38.76 & 75.89 \\
 & Conflict / $768$ & 90.46 & 93.73 & 81.14 & 87.87 & 97.02 & 41.98 & 79.33 \\
\midrule
Gemini-2 (v2) & Bare / $128$ & 92.93 & 96.22 & 83.58 & 73.41 & 96.33 & 50.28 & 78.24 \\
 & Bare / $768$ & \textbf{96.34} & \textbf{97.77} & \textbf{92.27} & 77.82 & 95.99 & \textbf{58.34} & \textbf{82.12} \\
 & Bare / $3072$ & 96.04 & 97.57 & 91.69 & 77.92 & \textbf{96.35} & 52.98 & 80.82 \\
\cmidrule(l){2-9}
 & Prefix-Aligned / $128$ & 83.21 & 89.74 & 64.62 & 85.83 & 93.98 & 40.89 & 75.98 \\
 & Prefix-Aligned / $768$ & 93.99 & 96.85 & 85.84 & \textbf{87.06} & 95.01 & 52.41 & \textbf{82.12} \\
\bottomrule
\end{tabular}
\caption{Matryoshka breakdown ($\times 100$) across SciFact overall (SF-All), Title-/Body-anchored slices ($n=222/78$), STS-B, Banking77, and 20NG; best per model family in \textbf{bold}.}
\label{tab:matryoshka}
\end{table*}

\begin{figure*}[t]
  \centering
  \includegraphics[width=\textwidth]{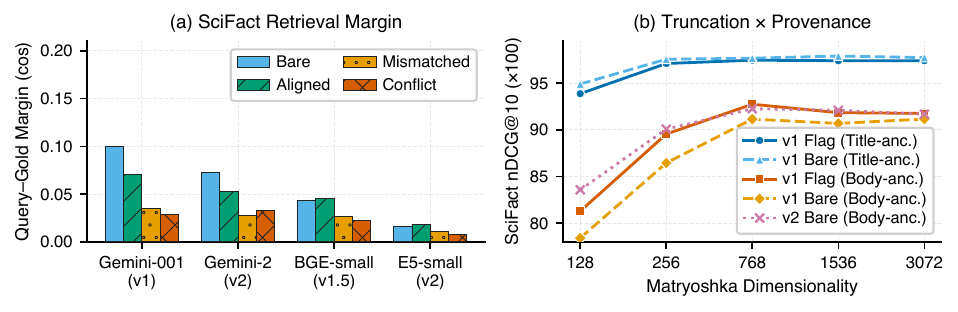}
  \caption{(a) SciFact query--gold cosine margin shrinks sharply under Mismatched and Conflict conditioning across all four neural encoders. (b) Truncation hits Body-anchored claims far harder than Title-anchored claims at $128$-d.}
  \label{fig:fig3}
\end{figure*}

\subsection{Mechanistic Geometry Analysis}

Mismatched and conflicting prefixes crowd unrelated documents into a narrow cone, raising corpus anisotropy and compressing retrieval margins (Figure~\ref{fig:fig3}(a)). Because the same instruction is prepended to every input, it adds a shared offset across the corpus. On 20NG, mean pairwise cosine climbs from $0.51$ (Bare) to $0.91$ under Conflict on Gemini-001, and rises from $0.50$ to $0.77$ on BGE-small even under Prefix-Aligned, which explains BGE's clustering drop. On SciFact, this crowding lowers Gemini-001's query--gold margin from $0.100$ (Bare) to $0.028$ under Conflict and more than halves E5's already small margin ($0.018 \to 0.008$).

Matryoshka truncation also interacts strongly with evidence provenance (Table~\ref{tab:matryoshka}, Figure~\ref{fig:fig3}(b)). As \citet{vitvitskyi2026mining} note in another setting, tied scores on a standard benchmark can diverge once operating conditions change; here, full-dimension ties hide wide gaps under compression. At $128$-d, Title-anchored claims stay above $93.8$ across Bare and Flag-Aligned runs because direct title keyword overlap is captured well by the leading coordinates. Body-anchored claims lose $8.1$--$12.8$ points between $3072$-d and $128$-d (falling to $78.4$ on Bare v1 and $81.3$ on Flag-Aligned v1) and drop to $64.6$ on Prefix-Aligned v2. Retrieval without title overlap thus relies much more on the trailing dimensions that heavy truncation removes.

Finally, cosine margins clarify why Gemini-001's dedicated \texttt{title} field avoids inline dilution. On Body-anchored claims, prepending titles inline lowers the query--gold margin relative to Body-only ($0.049 \to 0.046$), whereas passing the same title through the API \texttt{title} field raises it to $0.051$. Keeping the title in a separate parameter supplies title context without weakening body similarity.

\section{Qualitative Case Studies}

\begin{table*}[t]
\centering
\footnotesize
\renewcommand{\arraystretch}{0.88}
\setlength{\tabcolsep}{3.0pt}
\begin{tabular}{@{}lllll@{}}
\toprule
\textbf{ID} & \textbf{Stratum} & \textbf{SciFact Claim (abbreviated)} & \textbf{Contrast} & \textbf{Gold Rank} \\
\midrule
1110 & Title-anchored & Suboptimal nutrition is not predictive\ldots & v1: Flag $\to$ Conflict & $1 \to 261$ \\
198 & Body-anchored & CCL19 is absent within dLNs. & v1 / E5: Aligned $\to$ Conflict & $1 \to 63$ / $1 \to 15$ \\
913 & Body-anchored & PPAR-RXRs are inhibited by PPAR ligands. & E5: Aligned $\to$ Conflict & $1 \to 53$ \\
1278 & Title-anchored & \ldots co-IR blockade\ldots autoimmune events. & E5: Body-only $\to$ Title+Body & $8 \to 1$ \\
535 & Body-anchored & Hypertension\ldots in type 1 diabetes\ldots & v1: Body $\to$ TB $\to$ API Title & $2 \to 3 \to 2$ \\
\bottomrule
\end{tabular}
\caption{Representative SciFact claims showing cue conflicts and provenance shifts over $1{,}000$ abstracts (v1: Gemini-001; TB: Title+Body).}
\label{tab:cases}
\end{table*}

Table~\ref{tab:cases} lists five SciFact queries that illustrate these shifts. Under cue conflict, a contradictory prefix can overwhelm a short claim even when the aligned \texttt{taskType} flag is active; for claim 1110, adding a banking-intent prefix drops Gemini-001 from rank $1$ to $261$. Short biomedical queries are especially vulnerable. On claim 198 (\textit{``CCL19 is absent within dLNs''}), the gold abstract falls from rank $1$ to $63$ on Gemini-001 and to $15$ on E5, and claim 913 drops from rank $1$ to $53$ on E5.

Title formatting produces the opposite shift across our two strata. Claim 1278's gold title explicitly asks \textit{``Is autoimmunity the Achilles' heel of cancer immunotherapy?''}, so prepending it inline moves E5 from rank $8$ to $1$. Claim 535, by contrast, asks about hypertension in type 1 diabetes while its gold title (\textit{``Glucose tolerance and blood pressure''}) avoids those exact words; inline concatenation nudges Gemini-001 from rank $2$ to $3$, whereas the API \texttt{title} field restores rank $2$.

\section{Discussion and Pre-Deployment Checks}

Embedding wrappers act like agent harnesses \citep{shah2026harnesses}: small runtime choices rival model upgrades in impact, transfer poorly across backbones, and stay hidden in aggregate scores. Supervised linear probes adapt to global shifts \citep{hewitt2019designing} and miss anisotropy-driven drops in retrieval and clustering \citep{ethayarajh2019contextual}. Four checks catch most of these failures:

\noindent\emph{1. Verify the API contract.} Run a $50$-text check over every flag, field, and dimension for conditioning displacement and unit norms.

\noindent\emph{2. Match the trained interface.} Use each encoder's trained flags, tags, or bare text, and strip user prefixes so they cannot override cues.

\noindent\emph{3. Split validation by title overlap.} Evaluate title-overlapping and body-anchored slices separately \citep{robertson2004bm25f}, and test $128$-d truncation on the body-anchored slice.

\noindent\emph{4. Check geometry alongside probes.} Track corpus anisotropy and query--gold margins alongside probe accuracy to catch cone collapse.

\section{Conclusion}

Across four neural encoders and four tasks, benchmarks evaluate weights and wrappers together. API parameters can stop taking effect across releases without errors, contradictory text overrides structured flags, heavy truncation hits body-anchored retrieval most, and inline titles aid lexical matches while diluting body evidence. Auditing contracts, geometry, and provenance surfaces wrapper drift before deployment.

\section*{Limitations}

We test compact English subsets rather than full benchmarks, so scores are not leaderboard-comparable and 20NG clustering has wide CIs ($6$--$8$ points). Each condition uses one seed and prompt; paired tests omit multiple-comparison correction, and macro-averages lack CIs. Larger or multilingual encoders may differ, our Title-/Body-anchored split uses lexical overlap rather than human labels, and API results reflect endpoints at run time.

\clearpage
\bibliography{custom}

\end{document}